\documentclass[final]{opt2026}
\usepackage[T1]{fontenc}

\usepackage{booktabs}
\usepackage{multirow}  %
\usepackage{microtype}
\usepackage{xcolor}

\newcommand{\sd}[1]{{\fontsize{4.5}{5}\selectfont$\pm$#1}}

\makeatletter
\long\def\@makecaption#1#2{%
   \vskip 5pt
   \setbox\@tempboxa\hbox{#1: #2}%
   \ifdim \wd\@tempboxa >\hsize
       \begin{list}{#1:}{%
       \settowidth{\labelwidth}{#1:}
       \setlength{\leftmargin}{\labelwidth}
       \addtolength{\leftmargin}{\labelsep}
       \setlength{\topsep}{0pt}\setlength{\partopsep}{0pt}
        }\item #2 \end{list}\par
     \else
       \hbox to\hsize{\hfil\box\@tempboxa\hfil}
   \fi}
\makeatother

\title[Learning rate in a Mixture-of-Experts ResNet]{%
  On the role of Learning Rate\\in a Mixture-of-Experts ResNets}

\optauthor{%
\Name{Mateusz Pyla} \Email{mateusz.pyla@doctoral.uj.edu.pl} \addr{Jagiellonian University, Krakow, Poland} \\
\Name{Igor Podolak} \Email{igor.podolak@uj.edu.pl} \addr{Jagiellonian University, Krakow, Poland} \\ 
\Name{Stanislaw Kamil Jastrzebski} \Email{staszek.jastrzebski@gmail.com} \addr{Molecule.one}
}

\begin{document}

\maketitle

\vspace{-1.5em}
\begin{abstract}
Increasing the learning rate (LR) tends to improve generalisation and robustness. 
We investigate the role of step size for Mixture of Experts (MoE) models -- an increasingly popular paradigm in modern deep learning.
Apart from standard learning dynamics, the MoE layers make explicit, inspectable decision for every input.
In this work, we analyze mostly MoE ResNets on CIFAR dataset.
We observe that larger LR induces route independence for models with equal training error and load balanced.
These are particularly visible at the distribution shift cases.
We provide geometry-based rationale supporting this phenomenon.
We show that the effect is noticeable across various settings with multiple control experiments offering comprehensive empirical benchmarking.
\end{abstract}

\vspace{-0.5em}
\section{Introduction}
\label{sec:intro}
The learning rate is arguably the most important hyperparameter of neural network training: usually tuned first, interacting with other hyperparameters (such as batch size)~\cite{goyal2017large,jastrzebski2017three,li2024surge} and carefully selected when the model is scaled~\cite{yang2021mup,yang2021tp4}.
It shapes generalisation and acts as an implicit regulariser of the loss geometry: large steps steer training to flatter regions~\cite{hochreiter1997flat,keskar2017large,barrett2021igr,smith2021origin}.
Its role is largest early in training, when it controls the curvature the optimiser can enter~\cite{jastrzebski20break,jastrzebski2021fisher,cohen2021eos,li2019lr,lewkowycz2020catapult,foret2021sam}.

Another interesting line of optimisation research is detecting groups of samples that frequently change their predicted label, 
seldom after a single update during gradient-based training~\cite{rosenfeld2024outliers,toneva2019forgetting}.
Such groups (or pairs) of examples with opposing signals, are linked to shortcut learning~\cite{geirhos2020shortcut,sagawa2020dro}.

(Sparse) Mixture of Experts models are workhorse of modern machine learning architectures~\cite{fedus2022switch,lepikhin2021gshard,shazeer2017moe,riquelme2021vmoe}.
With the rapid increase of the MoE use, we notice large performance improvements of Large Language Models (LLMs)~\cite{dai2024deepseekmoe,jiang2024mixtral,muennighoff2024olmoe}. 
In a standard MoE layer there is a router, a mechanism which decides which experts process each input.
This makes only some parameters active with that decision being explicit and the route an observable of training: 
we can watch its evolution, perform ablations, re-route to another expert and ask how much the prediction depends on it.
\\ By default, the unregularised MoE models have tendency to routing collapse~\cite{chi2022collapse,zoph2022stmoe}.

\vspace{-0.5em}
\subsection{Hypotheses and contributions}
\begin{itemize}
  \itemsep0em
  \item We investigate how the learning rate influences the routing behaviour: load balancing (\ref{sec:app_balance}), fragility (\ref{sec:stability}), robustness (\ref{sec:robust}), shortcuts (\ref{sec:shortcuts}) and consistency (\ref{sec:app_path});
  We link the flip-flop routings and predicion oscillations, particularly visible for data with distribution shift;
  \item We identify the key behaviour: applying large LR increases irrelevance of routing decisions;
  We reason through geometric analysis (\ref{sec:geometry}) and provide rationale behind the impact of LR;
  \item Present comprehensive and systematic empirical benchmark for MoE ResNets on CIFAR. %
\end{itemize}

\begin{figure}[t]
  \centering
  \includegraphics[width=\linewidth]{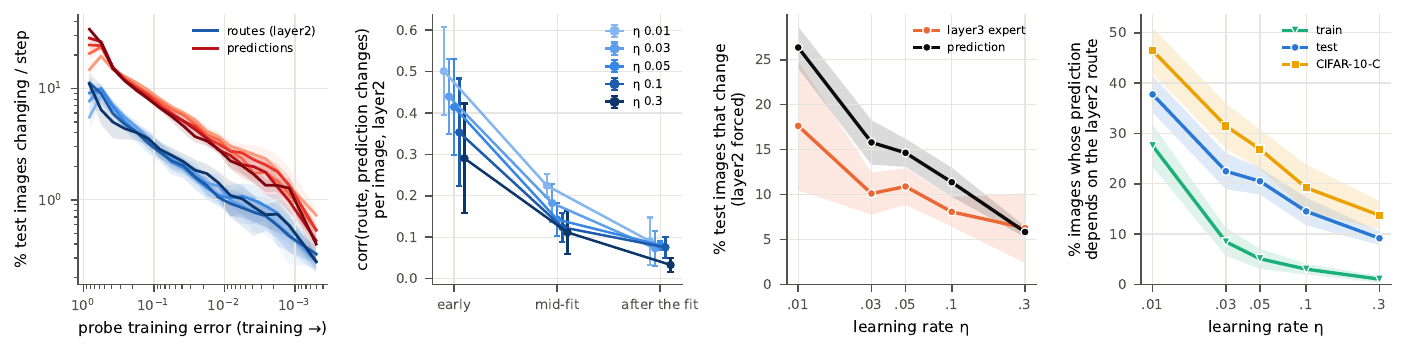}
  \caption{\textbf{A larger step size makes routing matter less.}
  \textbf{(a)}~Fraction of data with oscillating experts (blue) and predictions (red). The more intense the colour, the larger step $\eta$;
  \textbf{(b)}~Per-image correlation between route and prediction changes in different stages of training.
  For larger LRs the final predictions are more independent from the routing trajectory, especially from the beginning;
  \textbf{(c)}~Forcing the router in the earliest layer to another expert causes layer3 expert and prediction changes.
  For larger LRs this expert ablation is less significant;
  \textbf{(d)}~Share of images whose prediction depends on the earliest route decision.
  }
  \label{fig:fig1}
\end{figure}

\vspace{-0.5em}
\section{Experiments}
\label{sec:experiments}

In this section we guide through the main empirical observations and provide insight into the role of learning rate and other hyperparameters in MoE models.
Due to the space limitations, the detailed description of the individual experiments and additional results can be found in the Appendix~\ref{sec:app_add}.

\vspace{-0.5em}
\subsection{Setting}
\label{sec:setting}

Our primal focus is ResNet-20~\cite{he2016resnet} with MoE layers at the first convolution of layer2.0 and layer3.0 and at the classifier; 
four experts each, top-1, Switch aggregation $p_i E(x)$). In standard MoE (usually ViT based) the inputs are normalized hence
we use LayerNorm~\cite{ba2016layernorm} on the router input (\ref{sec:app_layernorm} provides insight why conditioned routing is better object of studies).
To avoid router collapses, we use auxiliary loss with strength $\alpha$. We consider in our experiments only runs with near perfect-balanced (final) routing.
To disentangle the effect of \emph{effective} regularisation we compare runs that match effective $\alpha = \alpha \cdot \eta $.
All presented runs fit the training set unless otherwise marked. 
Our control runs vary: model architectures~(\ref{sec:transformer}), datasets~(\ref{sec:cifar100}), optimisers~(\ref{sec:optims}), load-balancing techniques~(\ref{sec:lossfree}), 
initialisations~(\ref{sec:app_init}), weight decay~(\ref{sec:wd}), turning on data augmentation~(\ref{sec:controls}), label noise~(\ref{sec:app_labelnoise}), gating noise~(\ref{sec:controls})
and the relevant results can be found in corresponding sections in Appendix~\ref{sec:app_add}.
Models are evaluated at the best validation epoch; 
figures show means over seeds with $\pm$ one standard deviation. The presented results are averaged over $3-6$ seeds.
More training details can be found in ~\ref{sec:app_hyperparams}.

\vspace{-0.5em}
\subsection{Metrics}
\label{sec:metrics}

\paragraph{Router balance}

\begin{figure}[t]
  \centering
  \includegraphics[width=\linewidth]{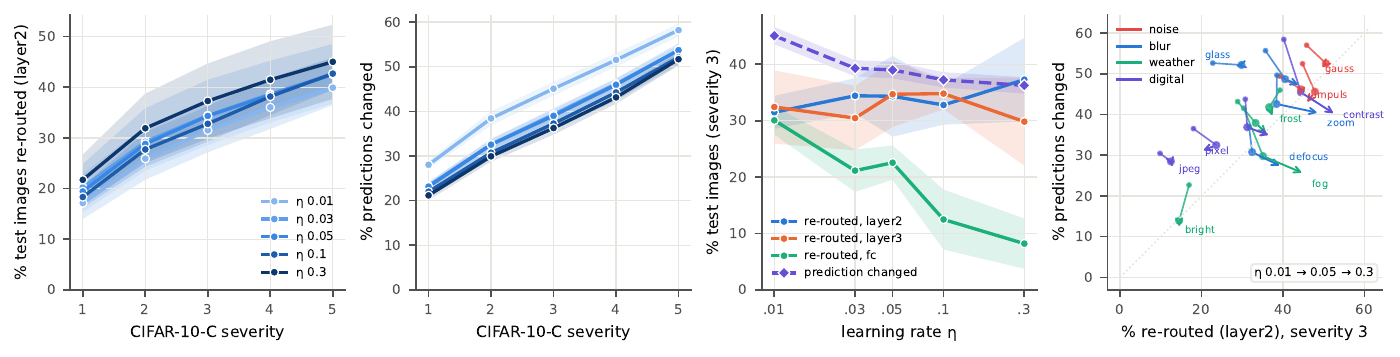}
  \caption{\textbf{More routing changes with bigger distribution shift.}
  Share re-routed \textbf{(a)}~at layer2 and
  \textbf{(b)}~predictions changed, against corruption severity across LRs.
  More detailed change of routing selections for fixed severity across \textbf{(c)}~sites and \textbf{(d)}~corruption types.
  Examples that re-route more also change more predictions and get worse accuracy. 
  For every 15 corruption types, there are less re-routings for larger LR and it grows with severity.
  }
  \label{fig:fig2}
\end{figure}

In this work, we analyze only runs with hard entropy (normalised by $\text{ln} 4$) above $ 0.9 $ thresold for at least 2 seeds, unless otherwise stated.
We also note the performance drop while applying the regularisation, however all the runs converge to zero training loss.
We apply two load-balancing techniques: auxiliary loss~\cite{fedus2022switch} (by default,~Figures~\ref{fig:fig1},~\ref{fig:fig2},~\ref{fig:fig3},~\ref{fig:fig4}bcd) and loss-free load-balancing~\cite{wang2024lossfree} (Sec~\ref{sec:lossfree}).
Our default metric is hard entropy, but in the appendix we provide also the soft entropy and the share of examples routed to the dominant expert.

\paragraph{Routing flip-flops}

We track how often routes and predictions change during training. 
By saving routing choices at every step, define flip-flop as a change of expert between steps.
We count them while fitting along the prediction oscillations and compare models with similar performance.

\paragraph{Re-routing}
For a trained model, we change the input~(\ref{sec:app_shortcuts}) or the intermediate activations~(\ref{sec:app_fragility}) and count the images whose expert changes. 

\paragraph{Route dependence}
We both use re-routing information and expert ablation (forcing to random other expert, passing through runner-up expert).
An image depends on the route if any change in undertaken decision changes its final prediction.

\paragraph{Sensitivity}
To understand better our hypotheses connected with routing decisions propagating forward the undetaken predictions,
we add a random change of a fixed strength to a layer's output (after BN, to compare faithfully versus dense net)~\cite{novak2018sensitivity,hoffman2019jacobian} and count flipped predictions.

\paragraph{Implicit regularisation}
Applying large LR is known to induce self-regularisation by steering the network to the flatter regions. 
We look where the curvature lives per parameter groups as well as impact of the other hyperparameters 
and which data causes the most influence on the loss landscape.

\vspace{-0.5em}
\subsection{A larger step reduces route dependence} %
\label{sec:stability}
\emph{This is the central observation.} We consistently notice that the final prediction is much less induced by the changes happening in the intermediate layers
(i) with the increase of learning rate; (ii) within each training towards the end of fitting~(Figure~\ref{fig:fig1}).
These changes are visible in dense networks, but at smaller scale and MoE layers amplify this phenomenon (Figures~\ref{fig:fig3}a,~\ref{fig:fig4}b).
The consequences are significant and gives a fresh perspective how to train MoE systems. 
On one hand, we want models to perform better, be robust (large LR);
on another we want specialisation, expert democratisation (small LR).
We link this observation with self-regularisation at the progressive sharpnening phase.

\vspace{-0.5em}
\subsection{OOD shift, more stable}
\label{sec:robust}

In this section, our goal is to analyze how LR induces the routing fragility.
We measure how the routing are affected with the input small perturbations.
CIFAR10-C~\cite{hendrycks2019cifar10c} offers a well-structured way to analyze the type and strength of input manipulation.
Our analysis~(Fig \ref{fig:fig2}) clearly points out that 
\textbf{(i)}~with the increasing  corruption we notice more impactful routing changes; 
\textbf{(ii)}~experiments with larger LR tend to generalise better OOD as expected but interestingly not due to smaller numbers of router changes in early layers;
\textbf{(iii)}~for global, low-frequency shifts there are more benefifts of applying larger LR; for local, high-frequency ones less. 
Concretely, for instance contrast, fog and brightness: notice as much re-routings, but much less prediction changes; higher accuracy preservation.
In~\ref{sec:app_fragility} we inspect the random and adversarial attacks on the images and intermediate activations~\cite{taori2020effective}.

\vspace{-0.5em}
\subsection{What the router is sensitive to}
\label{sec:shortcuts}

To complete the picture, we perform structured, both qualitative and quantitative analysis of undertaken shortcuts that steer the routing.
We apply various shortcut cues (at wide range of strengths) to find out what triggers the routing mechanism and individual expert seleciton.
Systematically, we notice background to be more dominant driving force to steer the routing decisions, not the central object.
This effect is visible across the learning rates, however in early epochs large step size induce  and weakens the colour and coarse cues.
Towards the end of training the background remains the router main shortcut at every step size. More detailed analysis in~\ref{sec:app_shortcuts}.

\begin{figure}[t]
  \centering
  \includegraphics[width=\linewidth]{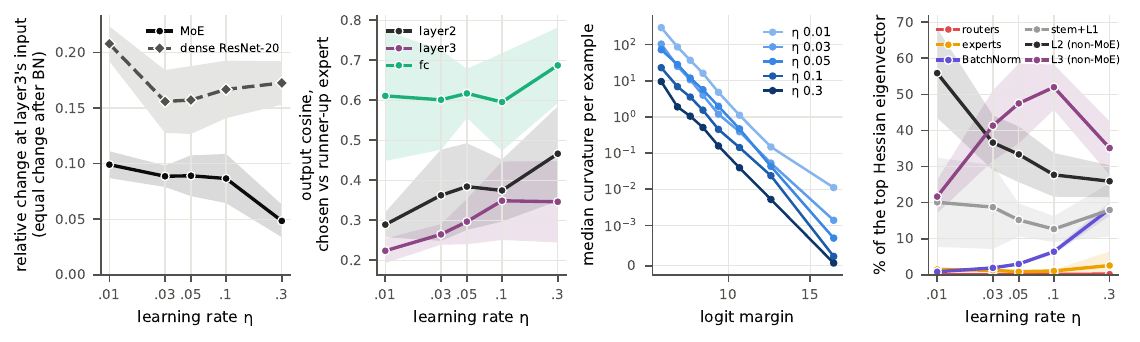}
  \caption{\textbf{Deeper undersanding of routing irrelevance.}
  \textbf{(a)}~The relative propagated change caused at the input of layer3, spatially averaged compared for MoE model and a standard model; 
  \textbf{(b)}~Experts' outputs are more similar for larger LRs, measured by the cosine similarity of their outputs;
  \textbf{(c)}~For larger LRs the curvature concentrates on a few low-margin examples (the fraction of examples with top 10\% curvature);
  \textbf{(d)}~The share of the top Hessian eigenvector by the parameter group.
  }
  \label{fig:fig3}
\end{figure}

\vspace{-0.5em}
\subsection{Geometry}
\label{sec:geometry}
After a MoE layer, the network learns to partially ignore changes to that layer's output~\cite{ma2021linearstability,dherin2022geometric}.
An equal change after layer2's BatchNorm shrinks more on its way to layer3 in the MoE than in the dense net (Figure~\ref{fig:fig3}a) and experts thus become more similar (Figure~\ref{fig:fig3}b).

As expected, a larger step leads to flatter solutions: the top Hessian eigenvalue decreases with the load-balancing regularisation not really influencing the value (Figure~\ref{fig:app_sharp})
and the curvature concentrates on a few low-margin examples on a few examples near the last router's decision boundary (Figure~\ref{fig:fig3}c,d; Appendix~\ref{sec:app_curvature}).

\vspace{-0.5em}
\section{Other control results}
\label{sec:controls}

Our goal is to understand the dynamics of MoE models and the role of underlying routing decisions. 
In a typical training there are multiple hyperparameters interplaying with each other 
and often times it is challenging to disentangle the behaviour.
To verify the impact of step size in our learning system, 
we run series of experiments varying any other hyperparameters to confirm the real cause.

\begin{figure}[t]
  \centering
  \includegraphics[width=\linewidth]{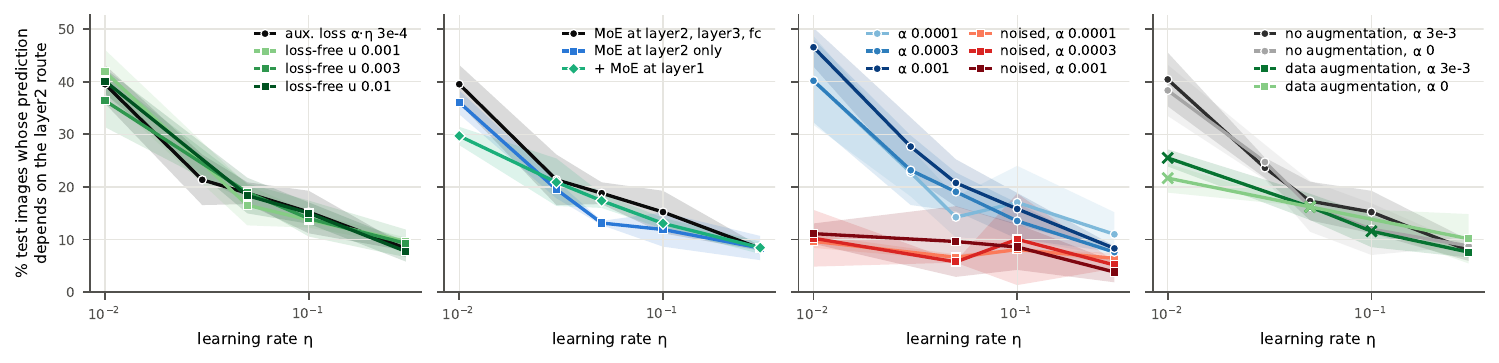}
  \caption{\textbf{Universality of our claims.}
  \textbf{(a)}~Loss-free approach does not change the effect of LR on routing independence;
  \textbf{(b)}~Injecting MoE layers only in the single residual block preserves mentioned effect;
  \textbf{(c)}~Contrary, turning gate noise dismantles it.
  Introducing stochasticity in the routing, makes models become much less sensitive to the routing decisions;  
  \textbf{(d)}~Augmentation as a natural regulariser making the role of LR smaller, yet still present.
  }
  \label{fig:fig5}
\end{figure}

\vspace{-0.5em}
\subsection{Loss-free load-balancing}
\label{sec:lossfree}
Alternatively, to disentangle direct effect of step size into the load-balancing mechanism, we apply an alternative regularisation~\cite{wang2024lossfree}.
Figure~\ref{fig:fig5}a confirms that the effect is induced by LR.

\vspace{-0.5em}
\subsection{AdamW and Muon}
\label{sec:optims}
Although the implicit regularisation through Edge of Stability is primarily established for (S)GD, 
there are corresponding variants for modern approaches~\cite{cohen2023adaptive}.
Each optimiser has its own range of learning rates, the behaviour is consistent and the decaying input irrelevance holds (Fig~\ref{fig:fig5}b).
Random and controlled change at MoE layer flips far fewer predictions than the same change in a dense network trained with the same parameters.
The effect also holds with loss-free method.
Muon reaches the lowest test error and its router logits grow with the step.

\vspace{-0.5em}
\subsection{Gate noising}
\label{sec:gatenoise}
Gating noise makes routes random during training. 
The network then learns to ignore them early: route dependence therefore is significantly less visible. 
This can be threated as natural regulariser against described effects.
Detailed analysis in~\ref{sec:app_gatenoise}.

\begin{figure}[t]
  \centering
  \includegraphics[width=\linewidth]{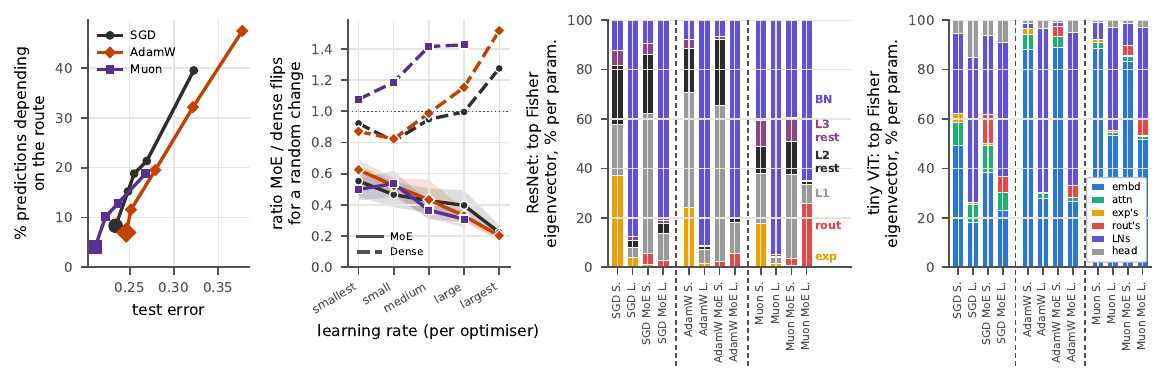}
  \caption{\textbf{Our findings are consistent across the optimisers.}. 
  We show Muon is outperforming AdamW and SGD in terms of generalisation and robustness.
  \textbf{(a)}~Change of predictions on the course of training
  and \textbf{(b)}~across the LRs, selected for each optimiser and scaled by the corresponding dense net.
  \textbf{(c)}~The split of the true Fisher vector by the parameter group, normalised by the number of parameters.
  Notice for Muon more energy is on routing mechanism and norm layers.
  \textbf{(d)}~Comparison with other architecture, Tiny ViT.
  }
  \label{fig:fig4}
\end{figure}

\vspace{-0.5em}
\subsection{Weight decay}
\label{sec:wd}
Route dependence falls with the LR for weight decay to $10^{-2}$ (Fig~\ref{fig:app_wd}a). 
Once $\eta\cdot\mathrm{wd} \gtrsim 5\cdot10^{-4}$, the router's weights decay to near zero 
and its four logits tie, so the router is trivial. %
(Fig~\ref{fig:app_wd}b).

\subsection{CIFAR-100}
\label{sec:cifar100}
With 100 classes routes matter more (59\,\% $\to$ 16\,\% vs 40\,\% $\to$ 8\,\%, Figure~\ref{fig:fig6}a);
however we notice weaker label specialisation (Figure~\ref{fig:fig6}b).
It is more related to semantics: visible correlations with 20 superclasses, and both kinds of alignment weaken at a larger step.

\vspace{-0.5em}
\subsection{Transformer-based models}
\label{sec:transformer}
\begin{figure}[h]
  \centering
  \includegraphics[width=\linewidth]{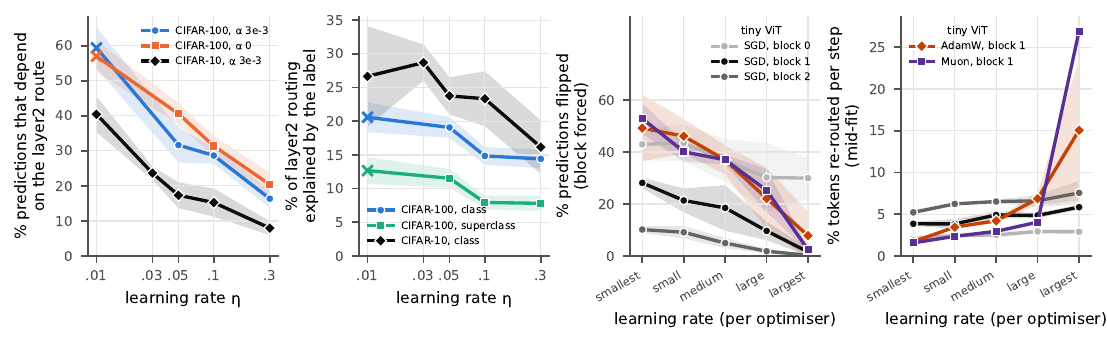}
  \caption{\textbf{Scaling up the observations.}
  \textbf{(a)}~Same models, but on CIFAR-100; the decay of routing dependence with the increase of LR is preserved and overall higher;
  \textbf{(b)}~Label alignment, mutual information between label and expert, divided by the routing entropy;
  \textbf{(c)}~Tiny ViT: share of test predictions flipped when every token of a block is forced to another expert;
  \textbf{(d)}~Share of tokens whose block expert changes per grad step in mid-training.
  }
  \label{fig:fig6}
\end{figure}

We repeat the study on a tiny ViT as used in~\cite{cohen2025central} (three blocks, an MoE in every MLP, routing per token). 
In blocks 1 and 2, route dependence falls almost to zero at a larger step under SGD, AdamW and Muon, 
while test error stays flat (Figure~\ref{fig:fig6}c), and routes even change more often per step (Figure~\ref{fig:fig6}d). 
Their routers become undecided and follow the rest of the image rather than the token itself (Fig~\ref{fig:app_tiny} and~\ref{fig:app_tiny_grid}) which is a clearly shortcut; 
the first block keeps its route dependence, as does the first block of a dense ViT.
Our preliminary experiments on ViT-S~\cite{dosovitskiy2021vit} confirms the observations and point out the importance of the first layer in the attention-based models.

\vspace{-0.5em}
\section{Conclusion}
\label{sec:conclusion}

In this work we examined carefully how learning rate drives the dynamics of Mixture of Experts models on the example of CIFAR with (MoE)-Resnet-20. 
At equal training error the route changes are decaying for all LR value equally. However, what changes is \emph{how much the prediction depends on them}.
Geometrically, the experts converge and the signal after the MoE block becomes much less sensitive to that block's output (more than a dense net does).
The curvature concentrates on a few low-margin examples. The effect holds across regularisers, balancing methods and optimisers.

\paragraph{Limitations}
\label{sec:limitations}

Our models are small and our data are CIFAR images. 
We study only top-1 routing (will use various expert routing schemes~\cite{zhou2022expertchoice,dai2024deepseekmoe})
In the future we plan higher-resolution, more fine-grained datasets, and richer family of models such as ResNeXt~\cite{xie2017resnext} and larger transformers.

\bibliographystyle{plainnat}
\bibliography{refs}%

\newpage
\appendix

\section{Metrics}
\label{sec:app_metrics}
All measures use fixed probe images: 1000 training images, 512 test images and 512 CIFAR-10-C images (Gaussian noise,
defocus blur, fog and JPEG at severity 3). Unless stated, trained models are evaluated at the best-validation checkpoint.
\paragraph{Error.} The error is the share of evaluated images misclassified at the last / best-validation checkpoint. 
This is for us indicator that the run did not converge if the training error did not reach $1 - \epsilon $ (we allow small tolerance for regularised runs).
\paragraph{Balance.} The hard usage entropy $H$ of an MoE layer is the entropy of the share of images sent to each expert,
divided by $\log 4$: 1 when all experts get the same share, 0 when one expert gets all images. Routers with $H < 0.5$ count
as collapsed and are left out of every measure that forces another expert.
\paragraph{Flip-flops.} At every optimiser step we record the expert of each probe image at each MoE layer, along with its prediction. 
A flip-flop is defined as a change between two consecutive steps. Learning rates are compared at equal training error on
the probes: early ($\ge 0.5$), mid-training ($0.05$--$0.3$) and after the fit ($\le 0.01$). 
The number of routing oscillations is accumulated over the corresponding windows.
\paragraph{Route dependence.} We force the router to each of the other three experts in turn, keeping the router's own gate
value. An image depends on the route if any forced expert changes its prediction. As a control, we add a random change of the
same size as the forced change to the layer's output.
\paragraph{Re-routing.} The share of images whose expert differs between a clean test image and a modified copy of it
(for instance: a CIFAR-10-C corruption, a recoloured background or object, an image reduced to one cue guiding the prediction).
\paragraph{Sensitivity.} We add a change to the output of one layer, sized relative to the clean activation right after the
following BatchNorm, so that MoE and dense networks get changes of equal size. The change points in a random direction, or
in the worst direction (the gradient of the loss). We report the share of predictions that flip. Attacks on the router
change the input instead, to shrink the router's margin (top-1 minus top-2 router logit).
\paragraph{Curvature.} The top eigenvalue and eigenvector $v$ of the training-loss Hessian (Lanczos~\cite{ghorbani2019hessian,yao2020pyhessian},
BatchNorm in evaluation mode), and the same for the true Fisher. We report the share of $v$ in each group of parameters, and
the curvature each training example adds along $v$, $h_i = v^\top H_i v$.
\paragraph{Label alignment.} The mutual information between an image's label and its expert, corrected for chance and
divided by the routing entropy: the share of the routing decision explained by the label.
\paragraph{Paths.} The path of an image is its expert at layer2, layer3 and fc. The distance between two paths is the
number of layers at which they differ (0--3). It is related to Levenshtein (edit) distance.

\newpage

\section{Training details}

All runs use batch size 500 and 100 epochs; weight decay $10^{-4}$
Using 20k CIFAR-10 subset for  training images is enough for the competitive numbers.  
They are evaluated at the epoch with the lowest validation error.

\subsection{Default setting}
\label{sec:app_default}

ResNet-20~\cite{he2016resnet} consists of: a stem convolution, three stages of three residual blocks, and a linear classifier (fc). 
The MoE layers replace the first convolution of the first block of stages 2 and 3, and the classifier. 
We build each to have four experts of the original size, top-1 routing, and the expert's output is scaled by its router probability. 
The router is conditioned through LayerNorm (Appendix~\ref{sec:app_layernorm}). 
We train with SGD, momentum 0.9, five warm-up epochs and a cosine schedule~\cite{loshchilov2017sgdr}, $\eta \in \{0.01, 0.03, 0.05, 0.1, 0.3\}$, 
no data augmentation and no gating noise. 
Balancing uses the auxiliary loss of~\cite{fedus2022switch} at a fixed
$\alpha\eta = 3\times10^{-4}$. 
Comparisons between settings use seeds three seeds; results on the default setting alone also use extra three seeds. 
AdamW~\cite{loshchilov2019adamw} uses $\eta \in [5\times10^{-4}, 10^{-2}]$ and Muon~\cite{jordan2024muon}
$\eta \in [5\times10^{-3}, 10^{-1}]$, each with a dense twin trained the same way.

\paragraph{Justification of chosen hyperparameters.}
With 20k images and no augmentation every shown run fits the training set, so learning rates can be compared at equal training error. 
Under SGD the balancing loss affects the router with the effective strength $\alpha\eta$ per step, 
so at a fixed $\alpha$ a larger step also balances more (Table~\ref{tab:R2_full}). 
We therefore fix $\alpha\eta$; $3\times10^{-4}$ is the smallest value that keeps layer2 balanced at every step.
We focus primarly at the earliest layer as it carries the most information about the input and influences the rest of the network.

\subsection{Layer Normalisation}
\label{sec:app_layernorm}
Input entering to transformer-based MoE models is after the normalisation layer, by default for ResNet MoE the signal would be distorted.
Without LayerNorm on its input, the router starts with most images on one expert: after the first epoch the usage
entropy is 0.27 at layer2 and 0.00 at fc, against 0.65 and 0.41 with LayerNorm. Under weak balancing such routers collapse in most runs, at the same test error. 
With LayerNorm, balance is a result of training rather than of the initialisation, which is why all our runs use it.

\subsection{Initialisation}
\label{sec:app_init}

\begin{figure}[h]
  \centering
  \includegraphics[width=0.75\linewidth]{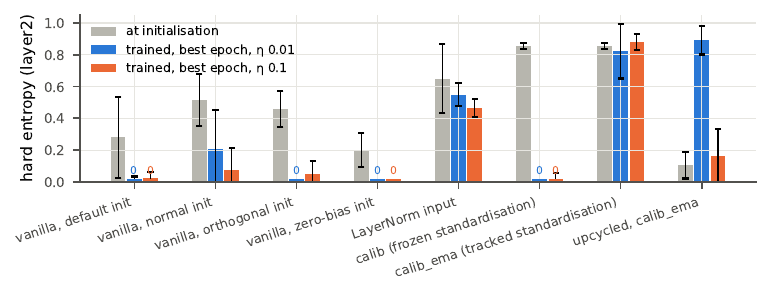}
  \caption{Router balance (hard usage entropy at layer2, 1 = all four experts used equally) at initialisation (grey)
  and after training (best-validation epoch) at $\eta = 0.01$ (blue) and $0.1$ (orange), for different router
  initialisations and input conditionings, without a balancing loss. These runs train with gating noise on. ``0'' = every
  seed collapsed onto one expert.}
  \label{fig:app_init}
\end{figure}

Without a balancing loss, every standard way to initialise the router ends with all images on one expert (Figure~\ref{fig:app_init}). 
LayerNorm on the router input keeps it partly balanced. 
Only a router whose input is standardised with statistics tracked during training (\emph{calib\_ema}) starts balanced and stays balanced.

\newpage

\section{Additional results}
\label{sec:app_add}

\subsection{Load balancing}
\label{sec:app_balance}

Table~\ref{tab:R2_full} shows how balanced the experts are used. At fixed $\alpha$ a larger step makes the experts more evenly distributed, 
because the balancing update per step is $\alpha\eta$. 
At fixed $\alpha\eta = 3\times10^{-4}$ layer2 and layer3 stay balanced at every step.

\begin{table}[h]
  \centering
  \caption{Hard usage entropy of layer2 / layer3 / fc (1 = all four experts used equally, 0 = one expert) at the
  best-validation epoch, mean $\pm$ sd over 6 seeds, at fixed $\alpha$ and at fixed $\alpha\eta$. Bold = best per row and
  site, underlined = mean within the best cell's $\pm$sd.}
  \label{tab:R2_full}
  {\scriptsize\setlength{\tabcolsep}{1.2pt}\resizebox{\linewidth}{!}{%
\begin{tabular}{@{}c@{\hspace{2pt}}lccccccccccccccc@{}}
\toprule
 & & \multicolumn{3}{c}{$\eta=0.01$} & \multicolumn{3}{c}{$\eta=0.03$} & \multicolumn{3}{c}{$\eta=0.05$} & \multicolumn{3}{c}{$\eta=0.1$} & \multicolumn{3}{c}{$\eta=0.3$} \\
\cmidrule(lr){3-5}\cmidrule(lr){6-8}\cmidrule(lr){9-11}\cmidrule(lr){12-14}\cmidrule(lr){15-17}
 & level & L2 & L3 & fc & L2 & L3 & fc & L2 & L3 & fc & L2 & L3 & fc & L2 & L3 & fc \\
\midrule
\multirow{7}{*}{\rotatebox[origin=c]{90}{fixed $\alpha$}} & 0 & \underline{.68}\sd{.33} & \underline{.58}\sd{.07} & \textbf{.65}\sd{.15} & \underline{.75}\sd{.36} & \textbf{.73}\sd{.27} & .45\sd{.17} & \underline{.62}\sd{.48} & \underline{.72}\sd{.35} & .48\sd{.06} & \textbf{.77}\sd{.38} & \underline{.54}\sd{.43} & .22\sd{.24} & .19\sd{.30} & \underline{.50}\sd{.43} & .12\sd{.18} \\
 & 1e-4 & .66\sd{.24} & .62\sd{.16} & \underline{.51}\sd{.12} & .67\sd{.27} & \textbf{.81}\sd{.11} & \textbf{.52}\sd{.13} & .59\sd{.47} & .62\sd{.27} & .31\sd{.13} & \textbf{.90}\sd{.13} & \underline{.77}\sd{.16} & .30\sd{.23} & .41\sd{.45} & .43\sd{.47} & .18\sd{.29} \\
 & 3e-4 & .68\sd{.21} & .69\sd{.13} & \textbf{.56}\sd{.13} & .78\sd{.20} & \underline{.83}\sd{.18} & \underline{.45}\sd{.25} & \textbf{.93}\sd{.09} & \underline{.81}\sd{.11} & \underline{.44}\sd{.24} & \underline{.89}\sd{.08} & .65\sd{.39} & .39\sd{.19} & .28\sd{.44} & \textbf{.87}\sd{.07} & .12\sd{.19} \\
 & 1e-3 & .63\sd{.30} & .81\sd{.13} & \textbf{.61}\sd{.11} & .94\sd{.05} & .93\sd{.06} & .41\sd{.20} & .93\sd{.14} & .90\sd{.10} & .45\sd{.13} & \underline{.97}\sd{.02} & \textbf{.97}\sd{.01} & .33\sd{.28} & \textbf{.98}\sd{.03} & .77\sd{.38} & .34\sd{.18} \\
 & 3e-3 & .89\sd{.11} & .89\sd{.07} & \textbf{.59}\sd{.24} & .99\sd{.01} & .97\sd{.02} & \underline{.48}\sd{.14} & .99\sd{.01} & .99\sd{.01} & \underline{.49}\sd{.24} & .99\sd{.01} & .99\sd{.01} & \underline{.52}\sd{.17} & \textbf{1.00}\sd{.00} & \textbf{1.00}\sd{.00} & \underline{.36}\sd{.14} \\
 & 1e-2 & .98\sd{.01} & .99\sd{.01} & .70\sd{.30} & \textbf{1.00}\sd{.00} & \textbf{1.00}\sd{.01} & \underline{.74}\sd{.09} & \textbf{1.00}\sd{.00} & \textbf{1.00}\sd{.00} & \textbf{.84}\sd{.12} & \textbf{1.00}\sd{.00} & \textbf{1.00}\sd{.00} & .52\sd{.08} & \textbf{1.00}\sd{.00} & \textbf{1.00}\sd{.00} & .69\sd{.15} \\
 & 3e-2 & \textbf{1.00}\sd{.00} & \textbf{1.00}\sd{.00} & \underline{.90}\sd{.10} & \textbf{1.00}\sd{.00} & \textbf{1.00}\sd{.00} & \underline{.91}\sd{.10} & \textbf{1.00}\sd{.00} & \textbf{1.00}\sd{.00} & \textbf{.93}\sd{.07} & \textbf{1.00}\sd{.00} & \textbf{1.00}\sd{.00} & \underline{.86}\sd{.11} & \textbf{1.00}\sd{.00} & \textbf{1.00}\sd{.00} & .80\sd{.07} \\
\midrule
\multirow{5}{*}{\rotatebox[origin=c]{90}{effective $\alpha\eta$}} & 1e-5 & .63\sd{.30} & \textbf{.81}\sd{.13} & \textbf{.61}\sd{.11} & .63\sd{.32} & \underline{.75}\sd{.13} & \underline{.53}\sd{.19} & .75\sd{.37} & \underline{.69}\sd{.37} & .38\sd{.19} & \textbf{.90}\sd{.13} & \underline{.77}\sd{.16} & .30\sd{.23} & .07\sd{.17} & .61\sd{.32} & .03\sd{.06} \\
 & 3e-5 & \underline{.89}\sd{.11} & \underline{.89}\sd{.07} & \textbf{.59}\sd{.24} & \textbf{.94}\sd{.05} & \textbf{.93}\sd{.06} & \underline{.41}\sd{.20} & \underline{.90}\sd{.07} & .86\sd{.19} & .21\sd{.23} & \underline{.89}\sd{.08} & .65\sd{.39} & \underline{.39}\sd{.19} & .41\sd{.45} & .43\sd{.47} & .18\sd{.29} \\
 & 1e-4 & .98\sd{.01} & \textbf{.99}\sd{.01} & \textbf{.70}\sd{.30} & \textbf{.99}\sd{.00} & \underline{.98}\sd{.01} & \underline{.42}\sd{.15} & .98\sd{.02} & \underline{.98}\sd{.02} & \underline{.44}\sd{.05} & .97\sd{.02} & .97\sd{.01} & .33\sd{.28} & .45\sd{.49} & .57\sd{.40} & .23\sd{.28} \\
 & \textbf{3e-4} & \textbf{1.00}\sd{.00} & \textbf{1.00}\sd{.00} & \textbf{.90}\sd{.10} & \textbf{1.00}\sd{.00} & \textbf{1.00}\sd{.01} & .74\sd{.09} & .99\sd{.00} & .99\sd{.00} & .68\sd{.10} & .99\sd{.01} & .99\sd{.01} & .52\sd{.17} & .98\sd{.03} & .77\sd{.38} & .34\sd{.18} \\
 & 1e-3 & \textbf{1.00}\sd{.00} & \textbf{1.00}\sd{.00} & \textbf{.99}\sd{.01} & \textbf{1.00}\sd{.00} & \textbf{1.00}\sd{.00} & \textbf{.99}\sd{.01} & \textbf{1.00}\sd{.00} & \textbf{1.00}\sd{.00} & .80\sd{.10} & \textbf{1.00}\sd{.00} & \textbf{1.00}\sd{.00} & .52\sd{.08} & \textbf{1.00}\sd{.00} & \textbf{1.00}\sd{.00} & .51\sd{.14} \\
\bottomrule
\end{tabular}}}

\end{table}

\subsection{Fragility}
\label{sec:app_fragility}

Table~\ref{tab:fragility} (top) shows how many predictions depend on the layer2 route. 
The share is the lowest on training images, higher on test images and highest on corrupted images (CIFAR-10-C), and it falls with increase of the learning step in all three.
The bottom part counts changes per optimiser step after the fit. 
The layer2 route changes equally often at every step size.
The last router (fc) calms down with the step (0.62\,\% $\to$ 0.14\,\%), and predictions change half as often (1.03\,\% $\to$ 0.53\,\%), also on corrupted images.
\begin{table}[h]
  \centering
  \caption{Fragility of the default setting (with $\alpha\eta = 3\times10^{-4}$, mean over 6 seeds). 
  Top: \% of images whose prediction flips when the layer2 router is forced to another expert (best-validation checkpoint); CIFAR-10-C = 512 test
  images with Gaussian noise, defocus blur, fog or JPEG at severity 3. Bottom: \% of test images whose layer2 expert, fc expert
  or prediction changes per optimiser step after the fit (training error $\le 1\,\%$).}
  \label{tab:fragility}
  \small\begin{tabular}{@{}llccccc@{}}
\toprule
 & & \multicolumn{5}{c}{learning rate $\eta$} \\
\cmidrule(l){3-7}
 & & 0.01 & 0.03 & 0.05 & 0.1 & 0.3 \\
\midrule
\multirow{3}{*}{\shortstack[l]{route dependence\\(layer2, \%)}} & train & 27.6 & 8.5 & 5.1 & 3.0 & 1.1 \\
 & test & 37.8 & 22.5 & 20.5 & 14.5 & 9.2 \\
 & CIFAR-10-C & 46.5 & 31.5 & 26.9 & 19.2 & 13.7 \\
\midrule
\multirow{4}{*}{\shortstack[l]{changes per step\\after the fit (\%)}} & layer2 route & 0.40 & 0.32 & 0.32 & 0.34 & 0.33 \\
 & fc route & 0.62 & 0.39 & 0.39 & 0.18 & 0.14 \\
 & prediction & 1.03 & 0.66 & 0.65 & 0.50 & 0.53 \\
 & prediction, C-10-C & 1.28 & 0.92 & 0.92 & 0.69 & 0.76 \\
\bottomrule
\end{tabular}

\end{table}

\begin{figure}[h]
  \centering
  \includegraphics[width=0.75\linewidth]{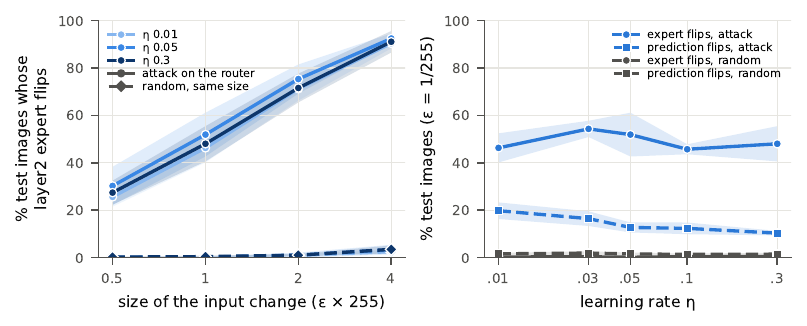}
  \caption{Attacks on the router vs random noise controls (default model, $\alpha\eta = 3\times10^{-4}$, best-validation
  checkpoint, 512 test images, mean $\pm$ sd over 6 seeds). \textbf{(a)}~\% of images whose layer2 expert flips against the
  size of the input change ($L_\infty$, pixels$/255$): a 10-step attack on the layer2 router (solid) vs uniform random noise
  of the same size (dashed). \textbf{(b)}~At $\epsilon = 1/255$: \% of images whose layer2 expert (solid) and prediction
  (dashed) flip, attack (blue) vs random noise (grey).}
  \label{fig:router_attack}
\end{figure}

Routers are fragile only in a few directions (Figure~\ref{fig:router_attack}, Table~\ref{tab:router_attack}). A tiny
input change chosen to attack the layer2 router flips its expert for about half of the test images at $\epsilon=1/255$.
Random noise of the same size, the trivial baseline, flips almost none. The attack works equally well at every step size,
so the routes do not get more robust. What changes is the effect: at $\eta=0.3$ half as many of these flips change the
prediction as at $\eta=0.01$ (10\,\% vs 20\,\%).
\begin{table}[h]
  \centering
  \caption{Attacks on each router at $\epsilon = 1/255$ (same setting as Figure~\ref{fig:router_attack}): \% of test
  images whose expert at that router flips, and whose prediction flips, under the attack / under random noise of the same
  size. At $\eta \ge 0.1$ some fc routers are collapsed.}
  \label{tab:router_attack}
  {\small\begin{tabular}{@{}llccccc@{}}
\toprule
 & & \multicolumn{5}{c}{learning rate $\eta$} \\
\cmidrule(l){3-7}
router & flipped (attack / random) & 0.01 & 0.03 & 0.05 & 0.1 & 0.3 \\
\midrule
\multirow{2}{*}{layer2} & its expert & 46 / 0.3 & 54 / 0.4 & 52 / 0.2 & 46 / 0.4 & 48 / 0.4 \\
 & the prediction & 20 / 1.6 & 16 / 1.9 & 13 / 1.6 & 12 / 1.4 & 10 / 1.5 \\
\midrule
\multirow{2}{*}{layer3} & its expert & 74 / 1.1 & 68 / 0.7 & 69 / 0.5 & 70 / 0.5 & 67 / 0.7 \\
 & the prediction & 32 / 2.2 & 21 / 1.7 & 21 / 1.4 & 17 / 1.6 & 15 / 1.2 \\
\midrule
\multirow{2}{*}{fc} & its expert & 74 / 0.9 & 76 / 0.7 & 69 / 0.8 & 47 / 0.2 & 35 / 0.1 \\
 & the prediction & 54 / 1.8 & 47 / 1.8 & 44 / 1.7 & 39 / 1.7 & 28 / 1.5 \\
\bottomrule
\end{tabular}
}
\end{table}

\begin{figure}[h]
  \centering
  \includegraphics[width=0.75\linewidth]{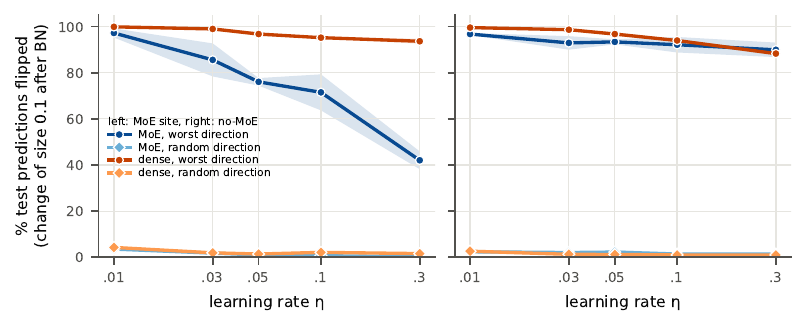}
  \caption{Worst-case vs random change of a layer's output (best-validation checkpoint, 512 test images, mean $\pm$
  sd over seeds 10/23/97). The change has size $0.1\times$ the clean activation, measured right after the following
  BatchNorm, along the gradient of the loss (dark) or a random direction (light); MoE (blues) vs dense ResNet-20 (oranges).
  Left: at layer2.0.conv1, the MoE site; right: at layer2.2.conv2, never an MoE.}
  \label{fig:act_attack}
\end{figure}

The same holds inside the network (Figure~\ref{fig:act_attack}). A random change of a layer's output flips almost
no predictions, while a change of the same size in the worst direction flips nearly all of them in the dense network.
After the MoE layer, the MoE network resists even the worst direction more and more as the step grows (97\,\% $\to$ 42\,\%
flipped). At a layer that is never an MoE, the MoE and dense networks are equally fragile.

\subsection{Other hyperparameters}
\label{sec:app_hyperparams}
Table~\ref{tab:app_controls} lists every control: test error, layer2 balance and route dependence at the
smallest and the largest step. Route dependence falls with the step in every row.
\begin{table}[h]
  \centering
  \caption{Controls at their smallest $\to$ largest step (seeds 10/23/97, best-validation checkpoint): test error, layer2
  balance $H$, and \% of test and CIFAR-10-C images whose prediction depends on the layer2 route (collapsed routers left out).
  $\dagger$: larger steps left out because the layer2 router collapsed or was switched off; $\ddagger$: loss-free Muon does
  not train at $\eta \ge 0.05$.}
  \label{tab:app_controls}
  {\small\resizebox{\linewidth}{!}{\begin{tabular}{@{}llccccc@{}}
\toprule
control & balancing & $\eta$ & test error & layer2 $H$ & route dep.\ (test) & route dep.\ (C10-C)\\
\midrule
\multicolumn{7}{@{}l}{\emph{balancing}}\\
default (auxiliary loss) & $\alpha\eta=3\cdot10^{-4}$ & 0.01 $\to$ 0.3 & 0.32 $\to$ 0.23 & 1.00 $\to$ 0.98 & 40 $\to$ 8\,\% & 48 $\to$ 13\,\%\\
auxiliary loss, fixed $\alpha$ & $\alpha=3\cdot10^{-3}$ & 0.01 $\to$ 0.3 & 0.32 $\to$ 0.23 & 0.91 $\to$ 1.00 & 40 $\to$ 8\,\% & 50 $\to$ 12\,\%\\
no balancing & $\alpha=0$ & 0.01 $\to$ 0.1$^\dagger$ & 0.32 $\to$ 0.24 & 0.88 $\to$ 0.93 & 38 $\to$ 12\,\% & 45 $\to$ 19\,\%\\
loss-free & $u=10^{-3}$ & 0.01 $\to$ 0.3 & 0.33 $\to$ 0.24 & 0.99 $\to$ 0.75 & 42 $\to$ 10\,\% & 48 $\to$ 11\,\%\\
loss-free & $u=10^{-2}$ & 0.01 $\to$ 0.3 & 0.32 $\to$ 0.23 & 1.00 $\to$ 1.00 & 40 $\to$ 8\,\% & 47 $\to$ 13\,\%\\
loss-free & $u=10^{-1}$ & 0.01 $\to$ 0.3 & 0.32 $\to$ 0.26 & 1.00 $\to$ 1.00 & 38 $\to$ 11\,\% & 47 $\to$ 16\,\%\\
loss on layer2 only & $\alpha\eta=3\cdot10^{-4}$ & 0.01 $\to$ 0.3 & 0.32 $\to$ 0.23 & 1.00 $\to$ 1.00 & 35 $\to$ 7\,\% & 41 $\to$ 10\,\%\\
loss on fc only & $\alpha\eta=3\cdot10^{-4}$ & 0.01 $\to$ 0.1$^\dagger$ & 0.32 $\to$ 0.24 & 0.78 $\to$ 0.88 & 35 $\to$ 16\,\% & 42 $\to$ 24\,\%\\
\midrule
\multicolumn{7}{@{}l}{\emph{router}}\\
no LayerNorm on the router input & $\alpha=3\cdot10^{-3}$ & 0.01 $\to$ 0.3 & 0.31 $\to$ 0.23 & 0.80 $\to$ 1.00 & 36 $\to$ 5\,\% & 45 $\to$ 6\,\%\\
shared expert & $\alpha=3\cdot10^{-3}$ & 0.01 $\to$ 0.3 & 0.30 $\to$ 0.22 & 0.99 $\to$ 1.00 & 17 $\to$ 5\,\% & 22 $\to$ 8\,\%\\
gating noise $\sigma=0.1$ & $\alpha\eta=3\cdot10^{-4}$ & 0.01 $\to$ 0.3 & 0.31 $\to$ 0.23 & 1.00 $\to$ 0.97 & 31 $\to$ 8\,\% & 41 $\to$ 11\,\%\\
gating noise $\sigma=0.3$ & $\alpha\eta=3\cdot10^{-4}$ & 0.01 $\to$ 0.3 & 0.31 $\to$ 0.24 & 1.00 $\to$ 0.67 & 25 $\to$ 6\,\% & 33 $\to$ 7\,\%\\
gating noise $\sigma=1$ & $\alpha\eta=3\cdot10^{-4}$ & 0.01 $\to$ 0.3 & 0.31 $\to$ 0.24 & 1.00 $\to$ 0.95 & 15 $\to$ 4\,\% & 20 $\to$ 7\,\%\\
early MoE site (layer1 + default) & $\alpha\eta=3\cdot10^{-4}$ & 0.01 $\to$ 0.3 & 0.32 $\to$ 0.25 & 1.00 $\to$ 0.99 & 30 $\to$ 8\,\% & 36 $\to$ 11\,\%\\
MoE at layer2 only & $\alpha\eta=3\cdot10^{-4}$ & 0.01 $\to$ 0.3 & 0.31 $\to$ 0.23 & 1.00 $\to$ 1.00 & 36 $\to$ 8\,\% & 42 $\to$ 11\,\%\\
router frozen at initialisation & $\alpha\eta=3\cdot10^{-4}$ & 0.01 $\to$ 0.3 & 0.33 $\to$ 0.23 & 1.00 $\to$ 0.99 & 42 $\to$ 13\,\% & 52 $\to$ 17\,\%\\
\midrule
\multicolumn{7}{@{}l}{\emph{optimiser}}\\
AdamW & $\alpha\eta=3\cdot10^{-5}$ & 0.0005 $\to$ 0.01 & 0.38 $\to$ 0.25 & 1.00 $\to$ 1.00 & 47 $\to$ 7\,\% & 53 $\to$ 9\,\%\\
Muon & $\alpha\eta=3\cdot10^{-4}$ & 0.005 $\to$ 0.05$^\dagger$ & 0.27 $\to$ 0.21 & 1.00 $\to$ 1.00 & 19 $\to$ 4\,\% & 25 $\to$ 7\,\%\\
AdamW & loss-free, $u=10^{-2}$ & 0.0005 $\to$ 0.01 & 0.38 $\to$ 0.28 & 1.00 $\to$ 0.83 & 47 $\to$ 6\,\% & 52 $\to$ 10\,\%\\
Muon & loss-free, $u=10^{-2}$$^\ddagger$ & 0.005 $\to$ 0.02 & 0.27 $\to$ 0.23 & 1.00 $\to$ 0.98 & 19 $\to$ 4\,\% & 27 $\to$ 5\,\%\\
\midrule
\multicolumn{7}{@{}l}{\emph{step size}}\\
constant learning rate & $\alpha\eta=3\cdot10^{-4}$ & 0.01 $\to$ 0.3 & 0.31 $\to$ 0.26 & 1.00 $\to$ 0.67 & 35 $\to$ 9\,\% & 41 $\to$ 13\,\%\\
experts at $0.25\times$ the learning rate & $\alpha\eta=3\cdot10^{-4}$ & 0.01 $\to$ 0.3 & 0.33 $\to$ 0.23 & 1.00 $\to$ 0.91 & 44 $\to$ 13\,\% & 51 $\to$ 22\,\%\\
\midrule
\multicolumn{7}{@{}l}{\emph{data / regularisation}}\\
data augmentation & $\alpha=3\cdot10^{-3}$ & 0.01 $\to$ 0.3 & 0.20 $\to$ 0.15 & 0.94 $\to$ 0.98 & 26 $\to$ 8\,\% & 33 $\to$ 14\,\%\\
20\,\% label noise & $\alpha=3\cdot10^{-3}$ & 0.01 $\to$ 0.3 & 0.47 $\to$ 0.40 & 0.87 $\to$ 0.97 & 53 $\to$ 17\,\% & 56 $\to$ 19\,\%\\
weight decay 0 & $\alpha=3\cdot10^{-3}$ & 0.01 $\to$ 0.3 & 0.32 $\to$ 0.24 & 0.98 $\to$ 1.00 & 39 $\to$ 7\,\% & 44 $\to$ 9\,\%\\
weight decay $5\cdot10^{-3}$ & $\alpha=3\cdot10^{-3}$ & 0.01 $\to$ 0.05$^\dagger$ & 0.29 $\to$ 0.20 & 0.98 $\to$ 1.00 & 37 $\to$ 9\,\% & 47 $\to$ 14\,\%\\
weight decay $10^{-2}$ & $\alpha=3\cdot10^{-3}$ & 0.003 $\to$ 0.02$^\dagger$ & 0.37 $\to$ 0.21 & 0.85 $\to$ 1.00 & 60 $\to$ 10\,\% & 66 $\to$ 16\,\%\\
CIFAR-100 & $\alpha=3\cdot10^{-3}$ & 0.01 $\to$ 0.3 & 0.59 $\to$ 0.49 & 0.97 $\to$ 0.99 & 59 $\to$ 16\,\% & n/a\\
\midrule
\multicolumn{7}{@{}l}{\emph{tiny ViT (block 1, $\alpha = 0.01$, $\eta_0 \to 10\eta_0$)}}\\
SGD & $\alpha=0.01$ & 0.1 $\to$ 1 & 0.42 $\to$ 0.42 & $\ge 0.99$ & 28 $\to$ 2\,\% & 30 $\to$ 3\,\%\\
AdamW & $\alpha=0.01$ & 0.001 $\to$ 0.01 & 0.42 $\to$ 0.40 & $\ge 0.99$ & 49 $\to$ 8\,\% & 56 $\to$ 10\,\%\\
Muon & $\alpha=0.01$ & 0.005 $\to$ 0.05 & 0.40 $\to$ 0.38 & $\ge 0.99$ & 53 $\to$ 2\,\% & 55 $\to$ 3\,\%\\
\bottomrule
\end{tabular}
}}
\end{table}

\subsubsection{Weight decay}

\begin{figure}[h]
  \centering
  \includegraphics[width=0.75\linewidth]{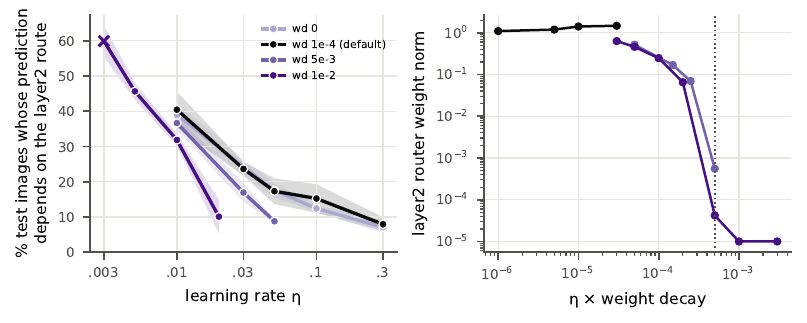}
  \caption{Weight decay 0, $10^{-4}$ (default), $5\times10^{-3}$ and $10^{-2}$ at fixed $\alpha = 3\times10^{-3}$,
  seeds 10/23/97, best-validation checkpoint. \textbf{(a)}~\% of test images whose prediction depends on the layer2 route
  (switched-off or collapsed routers left out; $\times$ = the run does not fit the training set). \textbf{(b)}~Norm of the
  layer2 router weights against $\eta \times$ weight decay; dotted: $5\times10^{-4}$.}
  \label{fig:app_wd}
\end{figure}

Weight decay has two regimes (Figure~\ref{fig:app_wd}). Up to $\eta\cdot\mathrm{wd} \approx 5\times10^{-4}$ route
dependence falls with the step as in the default model. Beyond it the router's weights decay to almost zero, its four
logits tie, and the router is effectively switched off; we leave these runs out.

\subsubsection{Injecting label noise}
\label{sec:app_labelnoise}
\begin{figure}[h]
  \centering
  \includegraphics[width=0.75\linewidth]{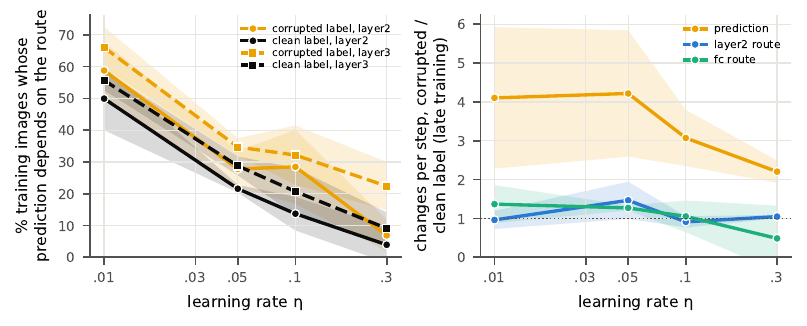}
  \caption{20\,\% label noise, fixed $\alpha = 3\times10^{-3}$, seeds 10/23/97. \textbf{(a)}~\% of training images whose
  prediction flips when the router is forced to another expert (best-validation checkpoint): images with a corrupted label
  (orange) vs a correct label (black), at layer2 (solid) and layer3 (dashed). \textbf{(b)}~Second half of training: changes
  per step of images with a corrupted label divided by those of images with a correct label (1 = equal), for predictions
  and for the layer2 and fc routes.}
  \label{fig:app_labelnoise}
\end{figure}

With 20\,\% of the training labels corrupted~\cite{arpit2017memorization,liu2020elr}, the network memorises the wrong labels. These memorised images
depend on the route more than images with a correct label, but this dependence also falls with the step
(Figure~\ref{fig:app_labelnoise}a). Their predictions keep changing 2--4 times more often late in training, while their
routes change as often as those of clean images (b).

\subsubsection{Gating noise strength}
\label{sec:app_gatenoise}

\begin{figure}[h]
  \centering
  \includegraphics[width=0.75\linewidth]{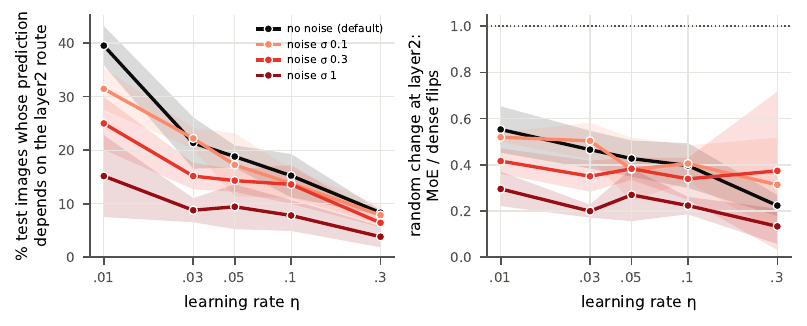}
  \caption{Gating noise of strength $\sigma$ added to the router logits during training ($\alpha\eta =
  3\times10^{-4}$, three seeds, best-validation checkpoint). 
  \textbf{(a)}~\% of test images whose prediction depends on the layer2 route (collapsed routers left out). 
  \textbf{(b)}~A random change of size 1 (after BatchNorm) at layer2: \% of test
  predictions flipped in the MoE divided by that in the dense ResNet-20 at the same $\eta$ (below 1 = damped).}
  \label{fig:app_gatenoise}
\end{figure}

Noise on the router logits during training makes the network ignore its routes already at a small step: route
dependence at $\eta = 0.01$ drops from 40\,\% without noise to 15\,\% at $\sigma = 1$ (Figure~\ref{fig:app_gatenoise}a).
It still falls with the step at every noise level, and the network after layer2 damps a random change more the stronger
the noise (b).

\subsection{Shortcuts}
\label{sec:app_shortcuts}
\begin{figure}[h]
  \centering
  \includegraphics[width=0.85\linewidth]{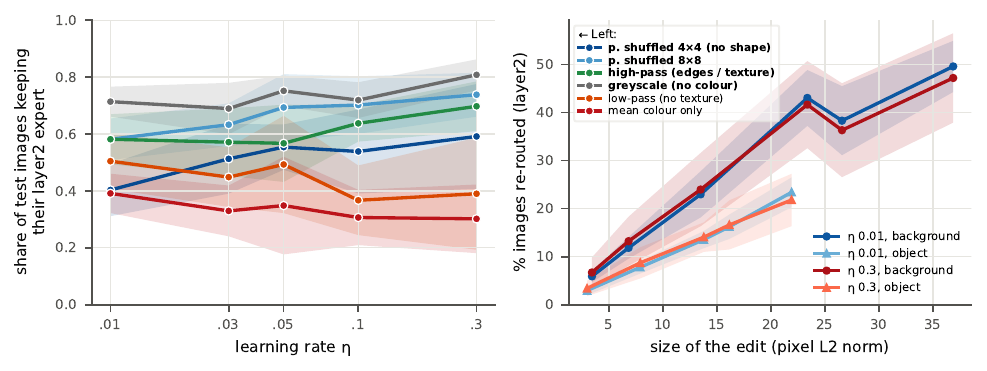}
  \caption{Shortcuts of the layer2 router ($\alpha\eta = 3\times10^{-4}$, mean $\pm$ sd over seeds). \textbf{(a)}~Early in
  training (training error $\approx 0.4$): share of test images that keep their layer2 expert when the image is reduced to
  one cue (shuffled patches, high-pass, greyscale, low-pass, mean colour). \textbf{(b)}~End of training: share of images
  re-routed by recolouring the background (darker) or the object (lighter), against the size of the edit; $\eta = 0.01$
  blues, $0.3$ reds.}
  \label{fig:app_shortcuts}
\end{figure}

The layer2 router mostly looks at colour and coarse shapes early in training, and less so at a larger step
(Figure~\ref{fig:app_shortcuts}a). At the end of training, changing the colour of the background moves the routes about
twice as much as changing the colour of the object (b).

\subsection{Sharpness}
\label{sec:app_sharp}
\begin{figure}[h]
  \centering
  \includegraphics[width=1.0\linewidth]{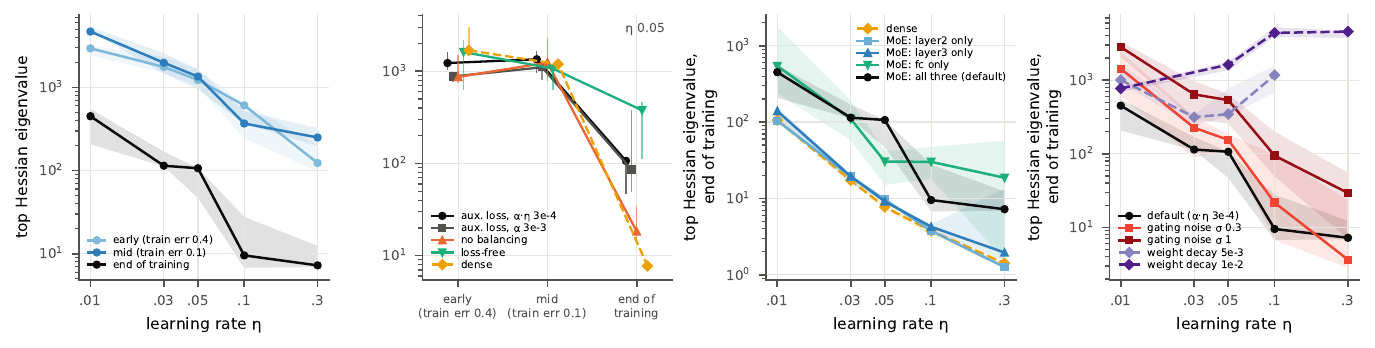}
  \caption{Top Hessian eigenvalue of the training loss (sharpness), logged during training (median of three seeds; band and bars: min--max). 
  Stages: the logged point nearest to training error 0.4 (early) and 0.1 (mid), and the end of training.
  \textbf{(a)}~Default MoE ($\alpha\eta = 3\times10^{-4}$) against $\eta$. 
  \textbf{(b)}~$\eta = 0.05$: auxiliary loss at $\alpha\eta = 3\times10^{-4}$ and at $\alpha = 3\times10^{-3}$, no balancing, loss-free balancing, dense ResNet-20.
  \textbf{(c)}~End of training against $\eta$: dense network, MoE only at layer2, only at layer3, only at the classifier, and at all three. 
  \textbf{(d)}~End of training against $\eta$: default, gating noise $\sigma$ = 0.3 and 1 ($\alpha\eta =
  3\times10^{-4}$), weight decay $5\times10^{-3}$ and $10^{-2}$ (fixed $\alpha = 3\times10^{-3}$; at
  $\eta\cdot\mathrm{wd} \gtrsim 5\times10^{-4}$ the router is switched off).}
  \label{fig:app_sharp}
\end{figure}

During training the LR classically sets the sharpness: early and in mid-training the top Hessian eigenvalue drops about
tenfold from $\eta = 0.03$ to $0.3$ (Figure~\ref{fig:app_sharp}a); 
all balancing methods and the dense network agree (b). 
They mostly differ only at the end of training, after the fit. 
The dense network then becomes very flat, while the MoE stays sharper, most of all with loss-free balancing. This extra sharpness comes from the MoE at the classifier: an MoE at
layer2 or layer3 alone ends as flat as the dense network, an MoE at the classifier alone ends as sharp as the full model (c).
Among the other factors we varied, only a large weight decay changes the sharpness during training (it keeps it high once the
router is switched off), and gating noise raises the end-of-training sharpness the more, the stronger it is
(Figure~\ref{fig:app_sharp}d).

\subsection{Curvature-driving examples}
\label{sec:app_curvature}
\begin{figure}[h]
  \centering
  \includegraphics[width=1.0\linewidth]{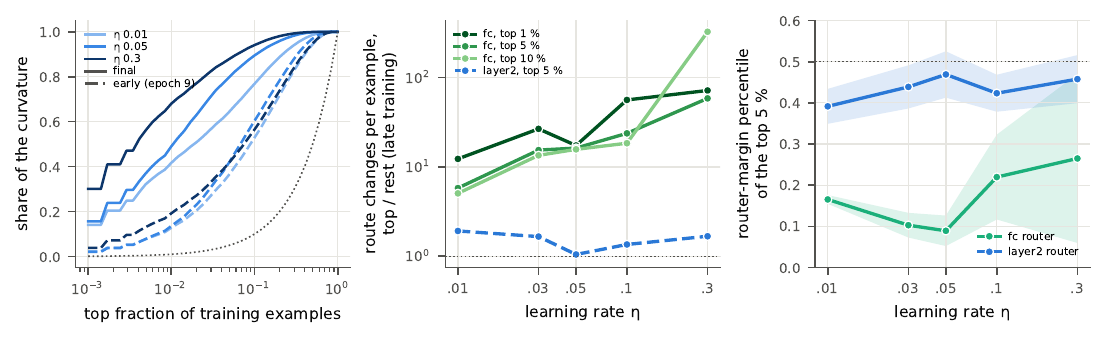}
  \caption{Examples responsible for the curvature (default model, $\alpha\eta = 3\times10^{-4}$, 6 seeds, 1000 training images; 
  $h_i$ = contribution of example $i$ to the curvature along the top Hessian eigenvector). 
  \textbf{(a)}~Share of the curvature carried by the top fraction of examples, early (epoch 9, dashed) vs final (solid). 
  \textbf{(b)}~Second half of training: route changes per example of the top 1 / 5 / 10\,\% (final $h_i$) divided by those of the other examples, at fc and at layer2. 
  \textbf{(c)}~Median router-margin percentile of the top 5\,\% among all examples (0.5 = typical, low = close to a routing boundary).}
  \label{fig:app_curv}
\end{figure}

A few training examples carry most of the curvature~\cite{paul2021datadiet,arpit2017memorization}, and more so at a larger step and later in training (Figure~\ref{fig:app_curv}a). 
These examples are the ones whose last-layer route keeps changing: late in training they
switch their fc expert 10--70 times more often than the other examples (b). 
They live close to the fc routing boundary (c), but interestingly not close to the layer2 one. 
Their curvature does not come from the router or expert parameters: along the top
curvature direction these carry under 2\,\% for these examples and for all others.

\subsection{Qualitative analysis}
\label{sec:app_qualitative}
\begin{figure}[h]
  \centering
  \includegraphics[width=1.0\linewidth]{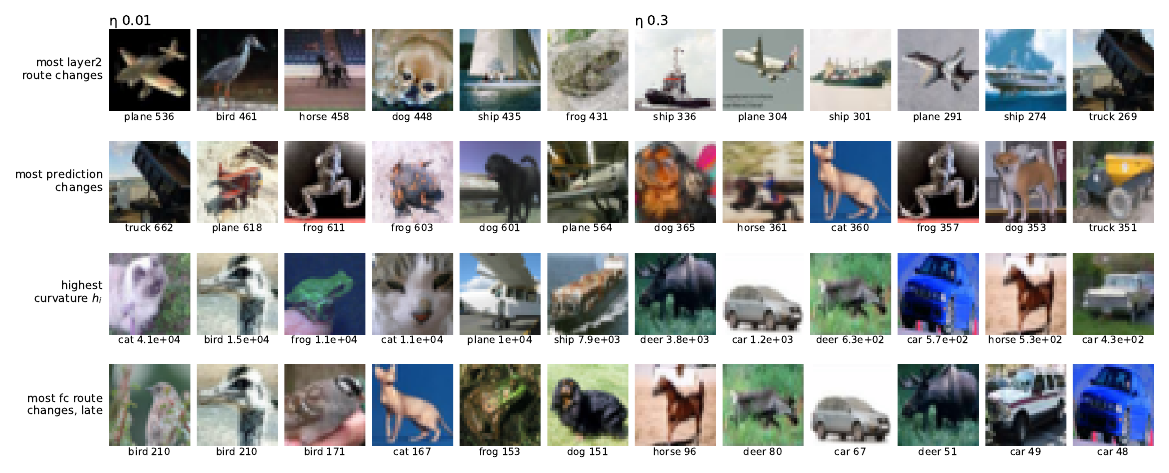}
  \caption{Training images with extreme behaviour (default model, seed 10), $\eta = 0.01$ (left) and $0.3$ (right). 
  Rows: most layer2 route changes over training; most prediction changes; 
  highest curvature $h_i$ (final checkpoint); 
  most fc route changes in the second half of training. 
  Under each image: its class and the count / $h_i$.}
  \label{fig:app_extremes}
\end{figure}

Figure~\ref{fig:app_extremes} presents the training images with the most extreme behaviour. 
At $\eta = 0.3$ the images whose layer2 route changes most often are ships and planes on plain sky or sea backgrounds.

\subsection{Paths}
\label{sec:app_path}
\begin{figure}[h]
  \centering
  \includegraphics[width=1.0\linewidth]{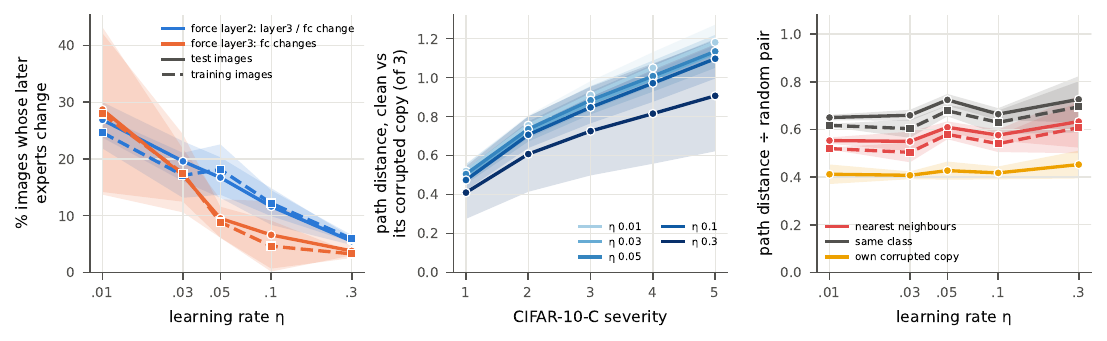}
  \caption{Routing paths (layer2 $\to$ layer3 $\to$ fc experts; $\alpha\eta = 3\times10^{-4}$, three seeds).
  \textbf{(a)}~Forcing another expert at layer2 (layer3): \% of images whose later experts change; test images solid, training images dashed. 
  \textbf{(b)}~Number of sites (of 3) whose expert differs between a clean test image and its CIFAR-10-C copy, against severity. 
  \textbf{(c)}~Path distance relative to a random pair (1 = chance): 10 nearest neighbours in dense-network features, same class, and own corrupted copy (severity 3); test solid, training dashed.}
  \label{fig:app_paths}
\end{figure}

When performing a forced change at layer2 or layer3, we count the changes of the later experts; 
We notice smaller amount of times at a larger learning step, 
for test and training images alike (Figure~\ref{fig:app_paths}a). 
A corruption moves the path more with severity, equally at every step (b).
Similar images, images of the same class and corresponding corrupted images indeed share their path more than random pairs do, 
and the step does not change this (c).

\subsection{Single-site MoE}
\label{sec:app_single}
\begin{figure}[h]
  \centering
  \includegraphics[width=0.75\linewidth]{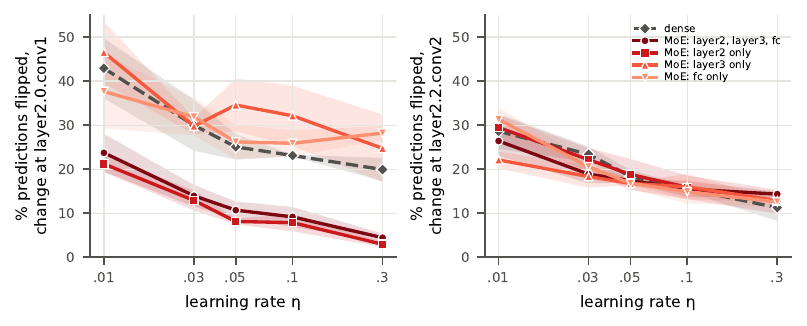}
  \caption{Random change of size 1 (after BatchNorm) at \textbf{(a)}~layer2.0.conv1 and \textbf{(b)}~layer2.2.conv2 (never
  an MoE): \% of test predictions flipped, for the dense ResNet-20 (grey, dashed) and MoE networks (reds: MoE at layer2,
  layer3 and fc; only at layer2; only at layer3; only at fc). Best-validation checkpoint, seeds 10/23/97.}
  \label{fig:app_single}
\end{figure}

The extra damping appears at whichever layer is an MoE, and only there (Figure~\ref{fig:app_single}). An
MoE at layer2 alone damps a change at layer2 as much as the full model. An MoE at layer3 or fc alone leaves layer2 at the
level of the dense network.

\subsection{What produces the damping}
\label{sec:app_mechanism}
\begin{figure}[h]
  \centering
  \includegraphics[width=1.0\linewidth]{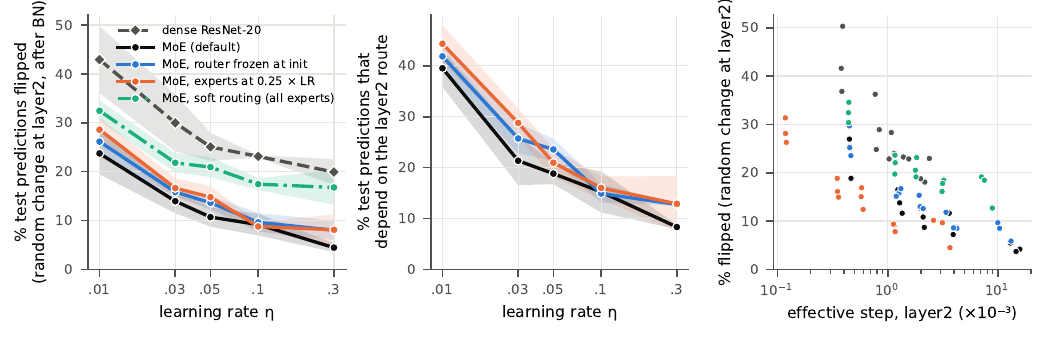}
  \caption{Which ingredient produces the damping ($\alpha\eta = 3\times10^{-4}$, seeds 10/23/97, best-validation
  checkpoint). \textbf{Left}:~\% of test predictions flipped by a random change of size 1 (after BatchNorm) at layer2, for the
  dense ResNet-20, the default MoE, a router frozen at initialisation, experts trained at $0.25\times$ the learning rate, and
  soft routing. \textbf{Middle}:~\% of test images whose prediction depends on the layer2 route. \textbf{Right}:~the same
  random change against the effective step of the layer2 weights, one point per run.}
  \label{fig:app_mechanism}
\end{figure}

\begin{figure}[h]
  \centering
  \includegraphics[width=0.75\linewidth]{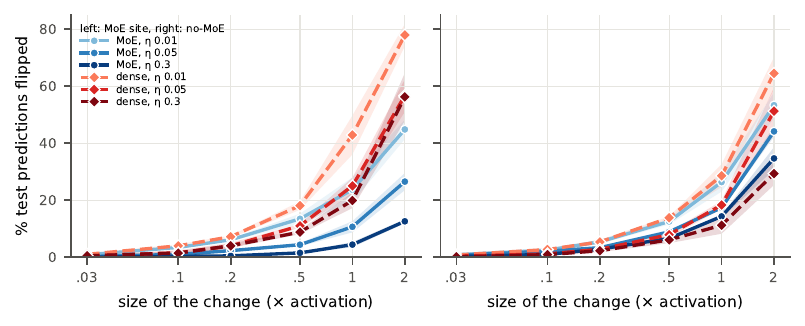}
  \caption{\% of test predictions flipped against the size of a random change (relative to the activation after
  BatchNorm), MoE (blues, solid) vs dense ResNet-20 (reds, dashed), $\eta$ = 0.01 / 0.05 / 0.3 (darker = larger). Left: at
  layer2.0.conv1, the MoE layer; right: at layer2.2.conv2, never an MoE. Seeds 10/23/97, best-validation checkpoint.}
  \label{fig:app_dose}
\end{figure}

We changed one ingredient at a time (Figure~\ref{fig:app_mechanism}). A router frozen at initialisation, which never
learns, damps a random change at layer2 almost as much as the default MoE, and its route dependence falls the same way.
Experts trained at a quarter of the learning rate also damp, although their effective step $\eta/\|w\|^2$ is then no
larger than that of a dense convolution (right). Soft routing, which sends every image through all four experts, loses most
of the damping. So the damping needs hard routing, not a learned router and not a large effective step.
The difference between MoE and dense networks appears for medium and large changes and grows with the step
(Figure~\ref{fig:app_dose}); at a layer that is never an MoE the two behave alike. Across all variants, the more the layer2
output varies with the chosen expert, the stronger the damping (Table~\ref{tab:app_variability}).
\begin{table}[h]
  \centering
  \caption{Routing variability $V$ (usage entropy $\times$ median relative size of a route change at layer2; 0 for soft
  routing, a collapsed router or a shared expert carrying the output) and the damping (flips for a random change at layer2,
  MoE divided by dense; below 1 = damped) at $\eta$ = 0.01 and 0.3. Last row: Spearman correlation across all runs at that
  $\eta$. Seeds 10/23/97, best-validation checkpoint.}
  \label{tab:app_variability}
  {\small\begin{tabular}{@{}lcccc@{}}
\toprule
 & \multicolumn{2}{c}{routing variability $V$} & \multicolumn{2}{c}{kick, relative to dense}\\
variant & $\eta=0.01$ & $\eta=0.3$ & $\eta=0.01$ & $\eta=0.3$\\
\midrule
gating noise $\sigma=1$ & 0.96 & 0.87 & 0.30 & 0.13\\
MoE at layer2 only & 1.03 & 0.99 & 0.49 & 0.15\\
no LayerNorm on the router & 0.84 & 1.02 & 0.50 & 0.15\\
loss on layer2 only & 1.01 & 0.91 & 0.50 & 0.19\\
default (auxiliary loss, $\alpha\eta=3\cdot10^{-4}$) & 1.01 & 0.93 & 0.55 & 0.22\\
early MoE site & 1.01 & 0.97 & 0.45 & 0.26\\
loss-free balancing & 1.02 & 0.89 & 0.57 & 0.31\\
gating noise $\sigma=0.1$ & 1.00 & 0.85 & 0.52 & 0.31\\
gating noise $\sigma=0.3$ & 0.99 & 0.66 & 0.42 & 0.37\\
router frozen at initialisation & 1.02 & 0.90 & 0.61 & 0.40\\
experts at $0.25\times$ the learning rate & 1.07 & 0.88 & 0.67 & 0.41\\
no balancing & 0.88 & 0.36 & 0.61 & 0.60\\
soft routing (all experts) & 0.00 & 0.00 & 0.76 & 0.84\\
shared expert & 0.23 & 0.10 & 0.75 & 0.89\\
loss on fc only & 0.79 & 0.00 & 0.59 & 1.29\\
\midrule
\multicolumn{5}{@{}l}{Spearman $\rho(V,\ \mathrm{ratio})$ across runs, $\eta$ = 0.01: -0.42, 0.03: -0.53, 0.05: -0.66, 0.1: -0.53, 0.3: -0.79}\\
\bottomrule
\end{tabular}
}
\end{table}

\subsection{When the damping is set}
\label{sec:app_schedule}
\begin{figure}[h]
  \centering
  \includegraphics[width=0.75\linewidth]{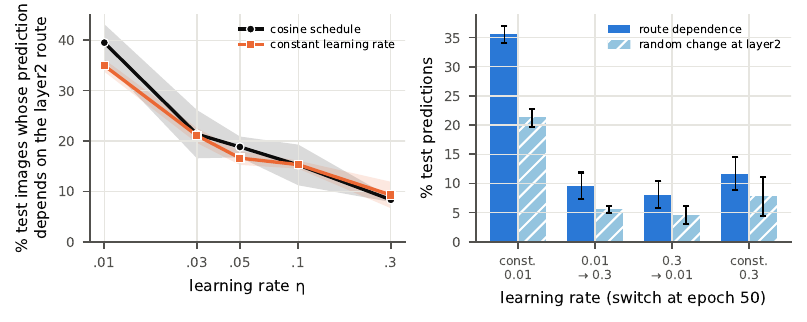}
  \caption{\textbf{(a)}~\% of test images whose prediction depends on the layer2 route, cosine schedule vs constant
  learning rate ($\alpha\eta = 3\times10^{-4}$, seeds 10/23/97, best-validation checkpoint). \textbf{(b)}~Learning rate switched
  at epoch 50 (final checkpoint): route dependence (dark) and \% of test predictions flipped by a random change of size 1 at
  layer2 (light, hatched), constant 0.01, $0.01 \to 0.3$, $0.3 \to 0.01$, constant 0.3.}
  \label{fig:app_schedule}
\end{figure}

The cosine schedule is not a yielding factor: with a constant step after the warm-up, route dependence falls with the step in the
same way (Figure~\ref{fig:app_schedule}a). The damping is set simply by the largest step the network has trained with. Switching
from $\eta = 0.3$ to $0.01$ halfway keeps the low route dependence of $0.3$, and switching from $0.01$ to $0.3$ reaches it
within 50 epochs (b).

\subsection{What routing is worth}
\label{sec:app_routecost}
At a small step, sending every image to a random expert at layer3 costs 6.7 points of test error; at $\eta = 0.3$ it
costs 1.7 (Table~\ref{tab:app_routecost}). At a large step the experts of layer2 or layer3 can even be merged into one
expert, the average of their weights, for less than one point. The last layer's routes keep mattering (28--39 points),
because nothing comes after them to damp a change.
\begin{table}[h]
  \centering
  \caption{Test error added (points, full test set) when one layer's routing is replaced: every image to a random expert,
  or the four experts merged into their weight average. Default model, $\alpha\eta = 3\times10^{-4}$, 6 seeds, best-validation
  checkpoint; fc only where it is balanced.}
  \label{tab:app_routecost}
  {\small\begin{tabular}{@{}llccccc@{}}
\toprule
 & & \multicolumn{5}{c}{learning rate $\eta$} \\
\cmidrule(l){3-7}
layer & replaced by & 0.01 & 0.03 & 0.05 & 0.1 & 0.3 \\
\midrule
\multirow{2}{*}{layer2} & a random expert & 2.9 & 1.6 & 1.2 & 1.1 & 0.4 \\
 & one merged expert & 1.5 & 1.0 & 0.6 & 0.8 & 0.4 \\
\midrule
\multirow{2}{*}{layer3} & a random expert & 6.7 & 3.4 & 2.2 & 2.0 & 1.7 \\
 & one merged expert & 5.9 & 2.0 & 1.4 & 1.1 & 0.9 \\
\midrule
\multirow{1}{*}{fc} & a random expert & 28.8 & 32.8 & 27.7 & 38.7 & -- \\
\bottomrule
\end{tabular}
}
\end{table}

\subsection{Generalisation or step?}
\label{sec:app_matched}
A larger step also gives a lower test error, so we check that the fall of route dependence is not just better
generalisation. We take each larger-step run at the checkpoint whose test error equals the best of $\eta = 0.01$
(Table~\ref{tab:app_matched}). Route dependence there is already almost what it is at the run's own best checkpoint: it is
set early and does not change as the test error improves later. Across all 22 controls, test error and the step move
together; the step keeps an effect of its own of about $-5$ points per decade beyond what test error explains.
\begin{table}[h]
  \centering
  \caption{Default model ($\alpha\eta = 3\times10^{-4}$), each larger-step run at the saved checkpoint whose test error is
  closest to the best of $\eta = 0.01$, vs its own best-validation checkpoint. Mean over seeds. At the matched checkpoint the
  larger-step runs have not yet fit the training set.}
  \label{tab:app_matched}
  {\small\begin{tabular}{@{}lccccc@{}}
\toprule
 & \multicolumn{5}{c}{learning rate $\eta$} \\
\cmidrule(l){2-6}
 & 0.01 & 0.03 & 0.05 & 0.1 & 0.3 \\
\midrule
epoch of the matched checkpoint & best & 37 & 33 & 37 & 43 \\
test error there & 0.322 & 0.303 & 0.314 & 0.311 & 0.301 \\
training error there & 0 & 0.07 & 0.12 & 0.08 & 0.09 \\
route dependence there (\%) & 40 & 24 & 20 & 16 & 8 \\
test error at best validation & 0.322 & 0.269 & 0.255 & 0.248 & 0.234 \\
route dependence at best validation (\%) & 40 & 21 & 19 & 15 & 8 \\
\bottomrule
\end{tabular}
}
\end{table}

\newpage
\section{Transformer-based models}
\label{sec:app_transformer}

\paragraph{Tiny ViT}
\label{sec:app_tiny_vit}
The tiny ViT~\cite{dosovitskiy2021vit} follows~\cite{cohen2025central}: three pre-norm blocks of width 64 on
4$\times$4 patches (64 patch tokens and a class token), with an MoE (four experts, top-1) in the MLP of every block and
routing per token. It is trained like the ResNet (20k images, 100 epochs, batch 500, cosine schedule) with SGD, AdamW or
Muon from $\eta_0$ to $10\eta_0$ ($\eta_0$ = 0.1, $10^{-3}$, $5\times10^{-3}$), $\alpha = 0.01$, which keeps every block
balanced, and no gating noise. Its routers decide on almost tied logits, so even weak gating noise removes the route
dependence by itself.

\begin{figure}[h]
  \centering
  \includegraphics[width=1.0\linewidth]{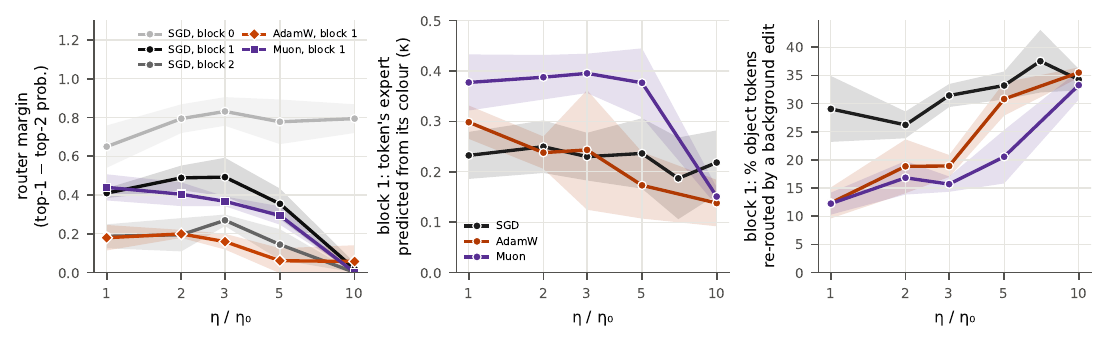}
  \caption{$\eta_0$ = 0.1 SGD, 0.001 AdamW, 0.005
  Muon). \textbf{(a)}~Median router margin (top-1 minus top-2 probability) per block. \textbf{(b)}~Block 1: how well a
  token's expert is predicted from the token's mean colour alone (Cohen's $\kappa$ on held-out images). \textbf{(c)}~Block 1:
  \% of the 16 object tokens that change expert when only the background is edited.
  Evaluated for Tiny ViT ($\alpha = 0.01$, best-validation checkpoint, three seeds;}
  \label{fig:app_tiny}
\end{figure}

\begin{figure}[h]
  \centering
  \includegraphics[width=0.75\linewidth]{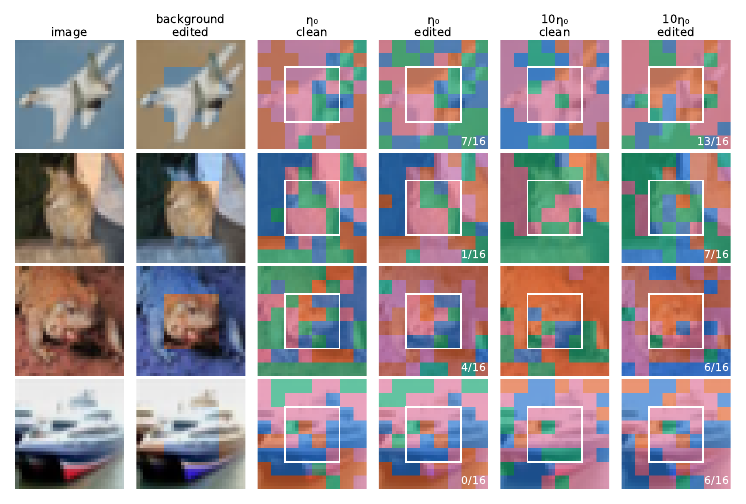}
  \caption{Per row: the image, a copy with red and blue swapped in the background only, 
  and the expert of every patch token (colour) for both. The white square marks the object tokens;
  the number counts the object tokens whose expert changed although only the background was edited.
  Evaluated for: Tiny ViT, AdamW, block 1, seed 10, at $\eta_0$ and $10\eta_0$.}
  \label{fig:app_tiny_grid}
\end{figure}

In blocks 1 and 2 the routers become undecided at a larger step (Figure~\ref{fig:app_tiny}a). 
The block-1 route then depends less on the colour of the token itself (b) and more on the rest of the image: 
editing only the background changes the expert of up to a third of the object tokens (c, and Figure~\ref{fig:app_tiny_grid}).

Table~\ref{tab:app_tiny_blocks} collects the route dependence and the re-routing per block.
\begin{table}[htbp]
  \centering
  \caption{Tiny ViT, $\alpha = 0.01$, mean over three seeds; $\eta_0 \to 10\eta_0$. Route dependence: \% of test
  predictions that flip when every token of the block is forced to one other expert (best-validation checkpoint).
  Re-routed: \% of tokens that change expert per optimiser step, at mid-fit (probe training error 0.05--0.30) and after the fit
  ($\le 0.01$).}
  \label{tab:app_tiny_blocks}
  \small
  \begin{tabular}{@{}llccc@{}}
    \toprule
    & & block 0 & block 1 & block 2 \\
    \midrule
    route dependence & SGD & 43 $\to$ 30 & 28 $\to$ 2 & 10 $\to$ 0 \\
                     & AdamW & 64 $\to$ 53 & 49 $\to$ 8 & 28 $\to$ 13 \\
                     & Muon & 68 $\to$ 68 & 53 $\to$ 2 & 23 $\to$ 2 \\
    \midrule
    re-routed, mid-fit & SGD & 2.1 $\to$ 2.9 & 3.8 $\to$ 5.8 & 5.2 $\to$ 7.6 \\
                       & AdamW & 1.1 $\to$ 3.6 & 1.7 $\to$ 15 & 3.5 $\to$ 10 \\
                       & Muon & 0.8 $\to$ 2.9 & 1.6 $\to$ 27 & 3.4 $\to$ 20 \\
    \midrule
    re-routed, after the fit & SGD & 0.1 $\to$ 0.1 & 0.2 $\to$ 0.3 & 0.4 $\to$ 0.5 \\
                             & AdamW & 0.2 $\to$ 0.7 & 0.4 $\to$ 4.5 & 0.8 $\to$ 2.1 \\
                             & Muon & 0.2 $\to$ 0.5 & 0.4 $\to$ 12 & 0.9 $\to$ 6.3 \\
    \bottomrule
  \end{tabular}
\end{table}

\paragraph{ViT-S}
\label{sec:app_vit}
We also trained a ViT-S with 4$\times$4 patches and MoE layers in blocks 3 and 7 and in the head, with gating noise on.
Without balancing, blocks 3 and 7 collapse at $\eta \ge 10^{-3}$ and the head always collapses; 
$\alpha = 0.01$ keeps blocks 3 and 7 balanced. 
Because gating noise by itself lowers route dependence (Appendix~\ref{sec:app_gatenoise}), we do not use these runs for our claims.

\newpage
\section{Further Discussion}
\label{sec:app_discussion}

\subsection{Clarification questions}
\label{sec:app_clarification}

\paragraph{Is it just due to better generalisation?} No. Taking each larger-step run at the checkpoint whose test error equals
the best of $\eta = 0.01$, route dependence is still 24, 20, 16 and 8\,\% for $\eta$ = 0.03, 0.05, 0.1 and 0.3, against
40\,\%.

\paragraph{Is it the experts' larger effective step?} Experts know only part of the data, so their weights grow less and their
effective step $\eta/\|w\|^2$ grows faster with $\eta$ than that one of a dense convolution. 
But for experts trained at a quarter of the learning rate, with a dense-like effective step, still the decay of route dependence is nearly the same.

\paragraph{Does the router have to learn?} No. A router frozen at initialisation gives similar effect. It needs hard routing:
soft routing prevents this phenomenon.

\paragraph{How is it related with expert specialisation~\cite{chen2022towards}?} We actively work on the answer to that which is general across the proposed settings.

\subsection{Negative results}
\label{sec:app_negative}

\begin{itemize}\itemsep0em
  \item A larger step size does not make the routers calmer: at equal training error routes change as often at every step.
  \item It does not make routing robust to corruption: a corruption re-routes exists for a third of the images at layer2 at every step.
  \item Using larger LR does not get the background shortcut away from the layer2 router.
  \item Larger step size does not force expert specialisation; if anything then reverse.
  \item The most trivial geometric explanations fail: the size of a forced swap does not shrink with the step;
  the routers and experts carry negligible the top curvature direction.
\end{itemize}

\subsection{Further steps}
\label{sec:app_further}

\begin{itemize}\itemsep0em
  \item Top-k routing, more experts and expert-choice routing~\cite{zhou2022expertchoice,dai2024deepseekmoe}.
  \item Larger models and datasets, and language MoEs~\cite{muennighoff2024olmoe}.
  \item Follow corrupted and attacked images during training, not only at the end.
  \item Online random perturbation (equal to the size of routing changes) to a dense networ, 
  to verify whether it is ignored.
\end{itemize}

\end{document}